\documentclass[10pt,twocolumn,letterpaper]{article}

\usepackage[pagenumbers]{cvpr}

\usepackage{caption} 

\usepackage{multirow}
\usepackage{pifont}

\definecolor{cvprblue}{rgb}{0.21,0.49,0.74}
\usepackage[pagebackref,breaklinks,colorlinks,allcolors=cvprblue]{hyperref}

\def\confName{CVPR}
\def\confYear{2027}

\title{EASSA: Environment-Adaptive Shared Subspace Alignment for\\Generalizable Deepfake Detection}
\author{
Heng Li \quad Xiang Zhang \quad Wenliang Weng \quad Daoyong Fu \quad Zhangjie Fu
\\
Nanjing University of Information Science \& Technology
}

\begin{document}
\maketitle

\begin{abstract}
Deepfake detectors achieve strong in-domain performance but often suffer substantial degradation when confronted with unseen forgery methods, source distributions, or post-processing conditions. A major reason for this limitation is that existing methods typically aggregate forged samples from heterogeneous sources into a unified binary classification framework, making it difficult to learn highly generalizable forgery representations. To address this limitation, we propose Environment-Adaptive Shared Subspace Alignment (EASSA), which explicitly models environment-specific forgery characteristics to learn transferable representations. Specifically, EASSA comprises three complementary components. First, an environment-routed projection jointly learns a shared subspace and environment-specific local subspaces to capture common and source-dependent forgery characteristics. Second, geometric regularization enforces orthonormality and promotes alignment between local and shared subspaces, facilitating the extraction of transferable forgery cues. Third, a weak environment-wise invariant risk minimization penalty encourages consistent classification behavior across environments, further enhancing generalization. Extensive experiments under cross-dataset, cross-forgery, and degradation settings demonstrate its superior generalization performance, while ablation studies validate the effectiveness and complementarity of these components.
\end{abstract}

\section{Introduction}

Face forgery detection has attracted increasing attention with the rapid proliferation of synthetic and manipulated facial content~\cite{tolosana2020}. Despite achieving promising in-domain performance, existing detectors often struggle to generalize to unseen domains, limiting their practical applicability. To address this challenge, researchers have explored various strategies to improve generalization. Some methods focus on learning discriminative forgery representations through frequency analysis~\cite{f3net2020,spsl2021,srm2021}, image blending~\cite{facexray2020,sbi2022}, reconstruction~\cite{recce2022}, and debiasing~\cite{iid2023,freqdebias2025,udd2025}. Others enhance generalization through data augmentation and training strategies~\cite{lsda2024,safe2026,cdfa2024,sladd2022,prodet2024}. More recently, pretrained representations~\cite{clip2021} and parameter-efficient adaptation techniques~\cite{effort2025,lora2022} have been widely explored, including hierarchical feature routing~\cite{dfdhr2026}, forensic adapters~\cite{fa2025}, spatiotemporal adapters~\cite{sta2025}, and normalization tuning~\cite{gend2026}.

\begin{figure}[t]
\centering
\includegraphics[width=\columnwidth]{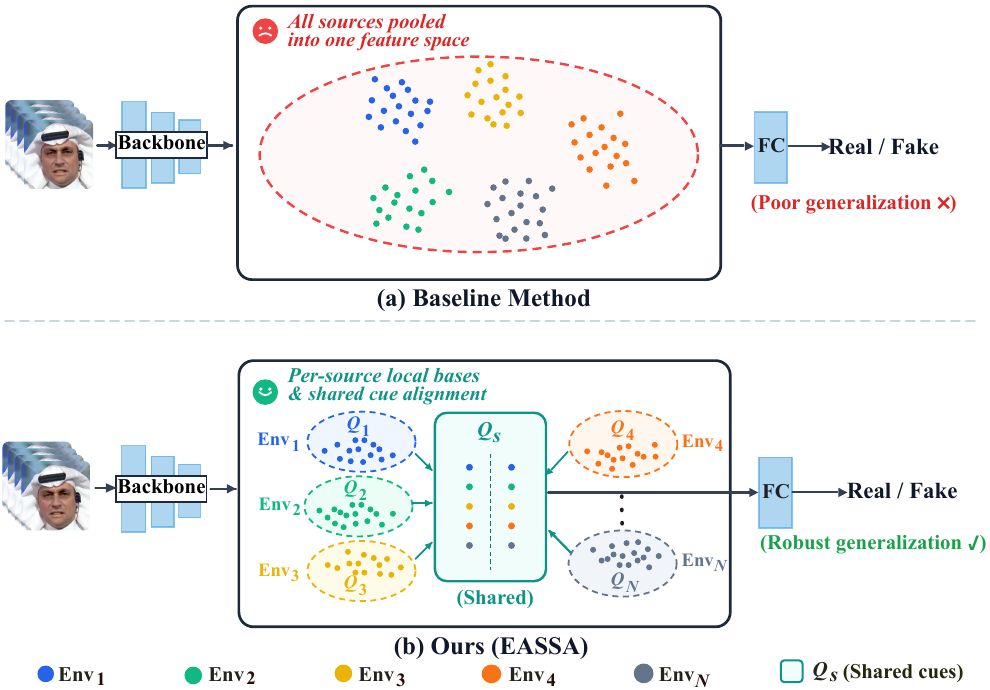}
\caption{\textbf{Motivation of EASSA.} Conventional pooled training often entangles source-specific artifacts with transferable forgery cues. In contrast, EASSA explicitly models environment-specific characteristics through local subspaces to facilitate the learning of a shared, transferable representation. Here, environments refer to labeled forgery-generation source groups rather than image backgrounds or scene categories.}
\label{fig:motivation}
\end{figure}

Although these methods have improved generalization to some extent, they overlook a critical limitation. As illustrated in Fig.~\ref{fig:motivation}(a), existing methods typically aggregate samples from heterogeneous sources into a unified feature space and learn a single decision boundary. However, this unified learning paradigm makes it difficult to capture forgery characteristics shared across different sources, as source-specific artifacts often provide strong discriminative cues during training, thereby causing the model to overlook what the different environments have in common. Consequently, detectors may achieve strong performance on training distributions but struggle to generalize to unseen forgery methods or data distributions~\cite{celebcdf,dfdc,dfdcp,uadfv2019,deepfakebench}.

This raises an important question: instead of treating the pooled training data as one homogeneous source, \textit{can we first model the forgery characteristics of different sources separately and then leverage them to jointly learn transferable forgery representations?} Motivated by this insight, we introduce the concept of \textbf{environments}, where each environment consists of forged samples produced by the same forgery-generation process—a manipulation method, a generator family or a dataset partition, as recorded by the source labels that accompany the data—and never an image background, a scene category or a per-image acquisition condition. As illustrated in Fig.~\ref{fig:motivation}(b), we divide the training data into $N$ environments, denoted as $\mathrm{Env}_1,\mathrm{Env}_2,\ldots,\mathrm{Env}_N$. For each environment, we learn an environment-specific local subspace, yielding $N$ local subspaces $\{Q_1,Q_2,\ldots,Q_N\}$. These local subspaces are jointly optimized with a shared subspace $Q_s$ to capture forgery characteristics across environments, thereby facilitating the learning of transferable representations for unseen forgery methods.

To effectively learn the shared subspace from environment-specific representations, we introduce three complementary strategies. First, we propose \textbf{environment-routed projection} to explicitly model source-specific variations while learning shared forgery representations. Specifically, each training sample is projected into both its corresponding local subspace and the shared subspace, and the resulting features are fused for joint optimization. Second, we design \textbf{geometric regularization} to encourage structured and consistent subspace representations, which promotes orthonormal bases within each subspace and aligns the local subspaces with the shared subspace, facilitating the transfer of forgery cues across environments. Finally, we introduce \textbf{weak environment-wise penalty}, inspired by invariant risk minimization~\cite{irm2019}, to encourage consistent classifier behavior across different environments and reduce reliance on source-specific discriminative cues. Together, these strategies facilitate the learning of a transferable shared subspace that generalizes to unseen forgery methods without requiring environment labels at inference. In summary, our contributions are as follows.

\begin{itemize}
\item \textbf{Environment-routed projection.} We formulate labeled source groups as training
environments and jointly learn an environment-specific local subspace for each of them
alongside one shared subspace. Each training sample is routed through its own local subspace
and through the shared one, and the two coordinates are fused for a single classifier; the local
route is used only during training.
\item \textbf{Geometric regularization.} We introduce a geometric objective comprising an
orthogonality loss and an alignment loss. The orthogonality loss keeps each basis well-conditioned,
and the alignment loss pulls each local subspace toward the shared one, keeping the training
coordinate close to the deployment coordinate.
\item \textbf{Weak environment-wise penalty.} We incorporate a weak IRM penalty on the shared
classifier along the fused training pathway, activated in stages. It penalizes the squared
sensitivity of each environment's cross-entropy to a dummy logit scale, complementing the geometric
constraints.
\end{itemize}

\section{Related Work}

\begin{figure*}[!t]
\centering
\includegraphics[width=\textwidth]{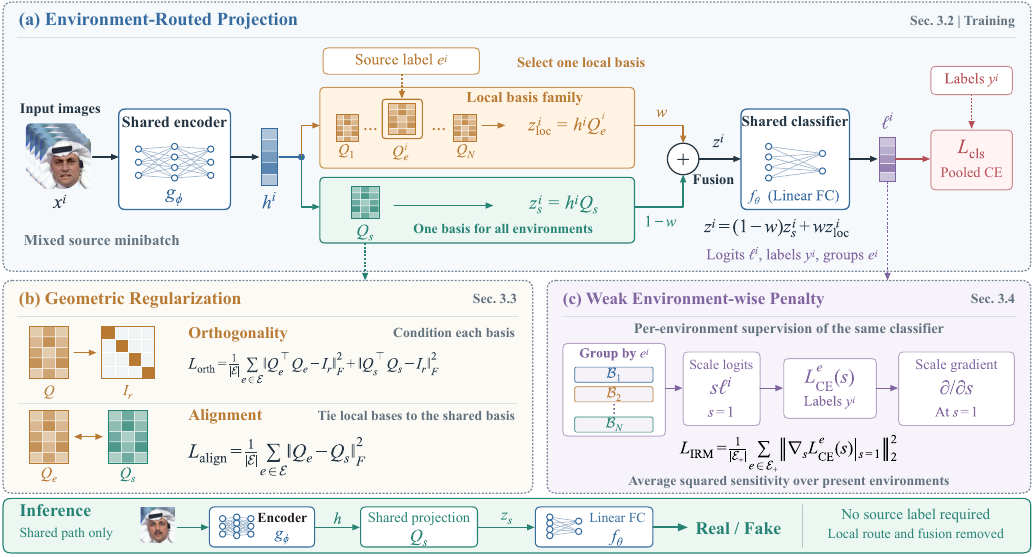}
\caption{\textbf{Overview of EASSA.} EASSA consists of three main modules: (1) environment-routed projection,
which uses the source label $e^{i}$ to select one local basis $Q_{e}^{i}$ and fuses its coordinate
$z^{i}_{\mathrm{loc}}=h^{i}Q_{e}^{i}$ with the shared coordinate $z^{i}_{s}=h^{i}Q_s$ before a single linear
classifier; (2) geometric regularization, which conditions each basis internally through
orthogonality and ties each local basis to the shared one through alignment; (3) weak
environment-wise penalty, which groups the logits by environment and penalizes the sensitivity of
the environment-wise cross-entropy to a dummy logit scale. At inference the local route and the
fusion are removed, and prediction uses the shared projection and the same classifier without a
source label.}
\label{fig:framework}
\end{figure*}

\subsection{Deepfake Detection without Source Labels}

Existing deepfake detection methods that do not explicitly utilize source labels have explored various strategies to improve generalization. Some methods capture forgery artifacts through frequency and phase analysis~\cite{f3net2020,spsl2021,srm2021}, blending boundaries~\cite{facexray2020,sbi2022}, and reconstruction residuals~\cite{recce2022}. Others mitigate identity leakage~\cite{iid2023}, frequency bias~\cite{freqdebias2025}, and positional or content biases~\cite{udd2025}. Data-centric approaches further enhance generalization through latent-space augmentation~\cite{lsda2024}, curriculum-based augmentation~\cite{cdfa2024}, adversarial training~\cite{sladd2022}, and progressive scheduling~\cite{prodet2024}. More recently, pretrained Vision Transformers~\cite{clip2021,vit2021} and parameter-efficient adaptation techniques~\cite{lora2022,effort2025} have enabled detection-specific approaches, including curriculum-guided adaptation~\cite{safe2026}, hierarchical feature routing~\cite{dfdhr2026}, forensic adapters~\cite{fa2025}, spatiotemporal adaptation~\cite{sta2025}, and normalization tuning~\cite{gend2026}. Despite these advances, most methods treat heterogeneous forgery samples as a unified binary classification dataset. As a result, transferable forgery cues may become entangled with source-specific artifacts, limiting generalization to unseen forgery methods.

\subsection{Deepfake Detection with Source Labels}

Unlike those methods that disregard source information, several studies leverage source labels or environment partitions to improve generalization. UCF~\cite{ucf2023} disentangles forgery representations into irrelevant, method-specific, and common components through multi-class supervision, conditional reconstruction, and contrastive learning. GD-FAS~\cite{gdfas2025} employs Gram--Schmidt orthogonalization and group-wise risk balancing to learn generalizable representations for face anti-spoofing. CRDA~\cite{crda2026} constructs heterogeneous environments through learned augmentation policies for causal invariance, while D$^3$~\cite{d3cvpr2025} leverages multiple generators and discrepancy modeling to improve cross-domain detection. These approaches are related to environment-aware learning principles, including invariant risk minimization~\cite{irm2019} and risk extrapolation~\cite{vrex2021}. In contrast, EASSA explicitly models environment-specific characteristics through local subspaces and jointly optimizes a shared subspace to capture transferable forgery cues. 
\section{Method}
\label{sec:method}

\subsection{Overview}
\label{sec:overview}

As illustrated in Fig.~\ref{fig:framework}, during training an input image $x^{i}$ is first fed into a
feature encoder $g_{\phi}$ shared by every source, which maps it to a feature
$h^{i}=g_{\phi}(x^{i})\in\mathbb{R}^{d}$. Based on its source-domain label $e^{i}$, the feature $h^{i}$ is
then projected into the corresponding environment-specific local subspace and a shared subspace,
yielding two $r$-dimensional representations. These representations are subsequently fused and fed
into a linear classifier shared across all environments, supervised by the binary real/fake label
$y^{i}$. During inference, since source-domain labels are unavailable, the local projection and fusion
operations are discarded, and the classifier operates solely on the shared representation. The
proposed framework consists of three key modules: (1) environment-routed projection, (2) geometric
regularization, and (3) weak environment-wise penalty, which are detailed in the following
subsections.

\subsection{Environment-Routed Projection}
\label{sec:proj}

The environment-routed projection jointly learns a shared subspace and environment-specific local subspaces to capture transferable and source-dependent forgery characteristics, respectively. Specifically, it maintains a shared projection matrix and a local projection matrix for each environment, each with rank $r$:
\begin{equation}
Q_s\in\mathbb{R}^{d\times r},
\qquad
\mathcal{Q}=\{Q_e\}_{e=1}^{N},
\quad
Q_e\in\mathbb{R}^{d\times r}.
\label{eq:bases}
\end{equation}
where $\mathcal{E}=\{1,\ldots,N\}$ denotes the set of environments, $Q_s$ represents the shared basis, $\mathcal{Q}=\{Q_e\}_{e=1}^{N}$ denotes the environment-specific local bases, and $r$ is their common rank. The local bases are organized as a tensor in $\mathbb{R}^{N\times d\times r}$ and constitute the only environment-specific parameters. All $N+1$ bases are initialized with orthonormal columns. For a sample $i$, the feature is projected into both subspaces:
\begin{equation}
z^{i}_{\mathrm{loc}}=h^{i}Q_{e}^{i}\in\mathbb{R}^{r},
\qquad
z^{i}_{s}=h^{i}Q_s\in\mathbb{R}^{r},
\label{eq:proj}
\end{equation}
where $Q_{e}^{i}$ is the local basis of sample $i$'s environment, and $z^{i}_{\mathrm{loc}}$ and $z^{i}_{s}$ denote the environment-specific and shared representations, respectively. For each sample, only the local basis corresponding to its environment is activated, enabling environment-aware feature modeling without multiple environment-specific classifiers. To ensure that both subspaces contribute to discriminative representation learning, we fuse their projected features and feed them into a unified linear classifier shared across all environments:
\begin{equation}
z^{i}=(1-w)\,z^{i}_{s}+w\,z^{i}_{\mathrm{loc}},
\qquad
\ell^{i}=f_{\theta}(z^{i}),
\label{eq:fuse}
\end{equation}
where $w$ controls the contribution of each projection, $z^{i}$ denotes the fused representation, and $\ell^{i}$ represents the classification logits. The convex fusion, together with subspace alignment, encourages consistency between training and inference representations. During inference, only the shared projection is retained, eliminating the need for environment labels:
\begin{equation}
\ell^{i}=f_{\theta}(z^{i}_{s}).
\label{eq:infer}
\end{equation}

Since both projections produce $r$-dimensional representations, the classifier remains unchanged between training and inference, with only its input representation differing. To further characterize the contribution of each local subspace, we express its basis as a deviation from the shared basis, $\Delta_e=Q_e-Q_s$, yielding:
\begin{equation}
z^{i}=h^{i}Q_s+w\,h^{i}\Delta_{e}^{i},
\label{eq:residual}
\end{equation}

This formulation decomposes the representation into a shared projection and an environment-specific offset, with the latter activated only during training. Thus, environment labels are required solely for selecting the corresponding local projection.

\subsection{Geometric Regularization}
\label{sec:geom}

To ensure stable feature fusion and consistency between training and inference, we introduce geometric regularization consisting of two complementary constraints: orthogonality and subspace alignment. The orthogonality constraint keeps every projection basis orthonormal. Each projection is then
non-expansive, and neither coordinate can grow beyond the scale of the input feature; without the
constraint a basis can acquire large singular values during training, and its coordinate would enter
the fusion at a scale set by the basis rather than by $w$. Following the geometry-preservation principle in~\cite{effort2025}, we apply this constraint to the projection bases rather than the backbone parameters:
\begin{equation}
L_{\mathrm{orth}}
=
\frac{1}{|\mathcal{E}|}\sum_{e\in\mathcal{E}}
\left\|Q_e^{\top}Q_e-I_r\right\|_F^2
+
\left\|Q_s^{\top}Q_s-I_r\right\|_F^2 ,
\label{eq:orth}
\end{equation}
where $I_r$ denotes the $r\times r$ identity matrix. This constraint encourages orthonormality of both the shared and environment-specific local bases.

The second constraint promotes alignment between local and shared subspaces to reduce discrepancies between training and inference representations. The two coordinates are combined elementwise in \eqref{eq:fuse}, so it is the basis matrices, not only the subspaces they span, that have to correspond. As indicated by \eqref{eq:residual}, excessive deviation enlarges the environment-specific offset, potentially compromising representation consistency. However, overly strong alignment may collapse local bases onto the shared basis, limiting their ability to capture environment-specific characteristics. Therefore, we introduce a balanced alignment constraint that encourages local bases to remain close to the shared basis while preserving their discriminative capabilities:
\begin{equation}
L_{\mathrm{align}}
=
\frac{1}{|\mathcal{E}|}\sum_{e\in\mathcal{E}}
\left\|Q_e-Q_s\right\|_F^2 ,
\label{eq:align}
\end{equation}
where $|\mathcal{E}|$ again averages the term over the environments.

\subsection{Weak Environment-wise Penalty}
\label{sec:irm}

While geometric regularization promotes structural consistency between local and shared subspaces, it does not explicitly constrain the classifier's behavior across environments. To address this limitation, we introduce a weak environment-wise penalty based on invariant risk minimization (IRM)~\cite{irm2019}, encouraging consistent classification behavior across environments. Rather than optimizing the full constrained IRM objective, we adopt a lightweight gradient-based penalty to improve training stability while preserving discriminative performance. Specifically, for each environment in a minibatch, we introduce a dummy scaling parameter $s=1$ and compute the gradient of the environment-specific cross-entropy loss with respect to $s$:
\begin{equation}
L_{\mathrm{CE}}^{e}(s)
=
\mathrm{CE}\left(\{s\,\ell^{i}\}_{i\in\mathcal{B}_e},
\{y^{i}\}_{i\in\mathcal{B}_e}\right),
\label{eq:envce}
\end{equation}
\begin{equation}
L_{\mathrm{IRM}}
=
\frac{1}{|\mathcal{E}_{+}|}
\sum_{e\in\mathcal{E}_{+}}
\left\|\left.\nabla_s L_{\mathrm{CE}}^{e}(s)\right|_{s=1}\right\|_2^2 ,
\label{eq:irm}
\end{equation}
where $\mathcal{B}_e$ indexes the samples of environment $e$ in the minibatch and
$\mathcal{E}_{+}$ the environments that it contains.

\subsection{Objective and Schedule}
\label{sec:obj}

The classification term is the cross-entropy on the pooled fused logits,
$L_{\mathrm{cls}}=\mathrm{CE}(\{\ell^{i}\},\{y^{i}\})$, and the complete objective is:
\begin{equation}
L
=
L_{\mathrm{cls}}
+
\lambda_{\mathrm{orth}}L_{\mathrm{orth}}
+
\lambda_{\mathrm{align}}(t)L_{\mathrm{align}}
+
\lambda_{\mathrm{IRM}}(t)L_{\mathrm{IRM}} ,
\label{eq:total}
\end{equation}

To ensure stable optimization, we adopt a progressive regularization strategy. Specifically, orthogonality regularization is applied from the beginning to maintain well-conditioned projection bases. Alignment regularization is subsequently introduced after the fused classifier stabilizes, followed by the weak IRM penalty to encourage consistent classification behavior across environments. Accordingly, the regularization weights are progressively activated as follows:
\begin{equation}
\begin{aligned}
\lambda_{\mathrm{align}}(t) &=
\begin{cases}
0, & t<t_{\mathrm{align}},\\[2pt]
\lambda_{\mathrm{align}}, & t\geq t_{\mathrm{align}},
\end{cases}\\[4pt]
\lambda_{\mathrm{IRM}}(t) &=
\begin{cases}
0, & t<t_{\mathrm{IRM}},\\[2pt]
\lambda_{\mathrm{IRM}}, & t\geq t_{\mathrm{IRM}},
\end{cases}
\end{aligned}
\label{eq:schedule}
\end{equation}
where $t$ denotes the training epoch, and $t_{\mathrm{align}}$ and $t_{\mathrm{IRM}}$ specify the activation epochs for alignment regularization and the weak IRM penalty, respectively. The orthogonality weight $\lambda_{\mathrm{orth}}$ remains active throughout training.

\section{Experiments}

\subsection{Experimental Setup}

\noindent\textbf{Datasets and evaluation protocols.} All experiments follow the DeepfakeBench
cross-dataset protocol~\cite{deepfakebench}. Models are trained on FaceForensics++ (FF++)
c23~\cite{faceforensics} and evaluated without any target-domain training on Celeb-DF
v1/v2~\cite{celebcdf}, DFDCP~\cite{dfdcp}, DFDC~\cite{dfdc} and DeepFakeDetection
(DFD)~\cite{deepfakebench}. Cross-forgery generalization uses the FF-domain split of
DF40~\cite{df402024}, and degradation robustness follows the DeeperForensics-1.0 perturbation
protocol~\cite{deeperforensics2020}. The four FF++ manipulation types---FF-DF, FF-F2F, FF-FS and
FF-NT---are the labeled source groups, so $N=4$.

\noindent\textbf{Implementation details.} EASSA is built on a frozen CLIP ViT-L/14
backbone~\cite{clip2021,vit2021} with Effort-style SVD residual
adaptation~\cite{effort2025}. We use this interface only; Effort's objectives are not used. We use
rank $r=256$, $w=\tfrac12$,
$\lambda_{\mathrm{orth}}=0.02$, $\lambda_{\mathrm{align}}=0.035$ and $\lambda_{\mathrm{IRM}}=0.01$,
with alignment and the environment-wise penalty enabled from epochs $t_{\mathrm{align}}=1$ and
$t_{\mathrm{IRM}}=2$; the trainable parameters total $1.51$M against the $304.7$M encoder. Inputs
are $224\times224$ crops with $8$ frames per video. Fake samples inherit the source group of their
manipulation type; real samples belong to no manipulation method and are balanced across the four
groups by a fixed hash of the video identifier, which keeps both classes present in every
environment.

\subsection{Cross-Dataset Generalization}

Table~\ref{tab:frame_cross_dataset} reports frame-level results, where EASSA attains the highest
average (0.901) with the largest gains on CDF-v1 and CDF-v2.

Table~\ref{tab:video_cross_dataset} gives the video-level comparison. EASSA obtains the best
five-target average (0.937 vs.\ 0.935 for SAFE). The gains concentrate on the Celeb-DF family,
where video-level AUC on CDF-v2 rises from 0.956 to 0.967. DFDC remains the hardest target for most methods; EASSA stays within 1.4 points of the best reproduced score there while leading the
overall average.

\begin{table*}[!t]
\centering
\small
\setlength{\tabcolsep}{6pt}
\caption{Frame-level cross-dataset comparison. All methods are trained on FF++
(c23)~\cite{faceforensics} and evaluated on the five unseen targets without target-domain training;
we present frame-level AUC scores. The asterisk marks results reproduced from the official weights
under the same protocol as EASSA, while the remaining rows are sourced from the original
publications. Bold and underline mark the best and second-best reported values.}
\label{tab:frame_cross_dataset}
\begin{tabular}{l|c|ccccc|c}
\toprule
Method & Venue & CDF-v1 & CDF-v2 & DFDCP & DFDC & DFD & Avg. \\
\midrule
UCF~\cite{ucf2023}         & ICCV 2023    & 0.779 & 0.753 & 0.759 & 0.719 & 0.807 & 0.763 \\
IDCNet~\cite{idcnet2024}   & TIFS 2025    & 0.814 & 0.809 & 0.741 & 0.724 & 0.847 & 0.787 \\
ProDet$^{*}$~\cite{prodet2024} & NeurIPS 2024 & 0.876 & 0.842 & 0.774 & 0.697 & 0.848 & 0.807 \\
LSDA~\cite{lsda2024}       & CVPR 2024    & 0.867 & 0.830 & 0.815 & 0.736 & 0.880 & 0.826 \\
Effort$^{*}$~\cite{effort2025} & ICML 2025 & 0.863 & 0.882 & 0.876 & 0.815 & \underline{0.933} & 0.874 \\
FreqDebias~\cite{freqdebias2025} & CVPR 2025 & 0.875 & 0.836 & 0.824 & 0.741 & 0.868 & 0.829 \\
FA$^{*}$~\cite{fa2025}     & CVPR 2025    & \underline{0.914} & 0.899 & \underline{0.890} & 0.843 & \underline{0.933} & 0.896 \\
SAFE$^{*}$~\cite{safe2026} & AAAI 2026    & 0.907 & \underline{0.910} & \textbf{0.898} & 0.838 & \textbf{0.937} & \underline{0.898} \\
DFD-HR$^{*}$~\cite{dfdhr2026} & CVPR 2026 & 0.886 & 0.878 & 0.874 & \textbf{0.853} & 0.921 & 0.882 \\
\midrule
EASSA & This work & \textbf{0.937} & \textbf{0.923} & 0.886 & \underline{0.845} & 0.916 & \textbf{0.901} \\
\bottomrule
\end{tabular}
\end{table*}

\begin{table*}[!t]
\centering
\small
\setlength{\tabcolsep}{6pt}
\caption{Video-level cross-dataset comparison, with the same protocol as
Table~\ref{tab:frame_cross_dataset}. The asterisk marks results reproduced from the official
weights under the same DeepfakeBench splits, preprocessing and video-level aggregation as EASSA,
while the remaining rows are sourced from~\cite{wang2026qtfp} and the original publications.}
\label{tab:video_cross_dataset}
\begin{tabular}{l|c|ccccc|c}
\toprule
Method & Venue & CDF-v1 & CDF-v2 & DFDCP & DFDC & DFD & Avg. \\
\midrule
SBI~\cite{sbi2022}         & CVPR 2022    & 0.892 & 0.886 & 0.848 & 0.717 & 0.827 & 0.834 \\
UCF~\cite{ucf2023}         & ICCV 2023    & 0.919 & 0.837 & 0.770 & 0.742 & 0.867 & 0.827 \\
LSDA~\cite{lsda2024}       & CVPR 2024    & 0.933 & 0.875 & 0.812 & 0.701 & 0.881 & 0.840 \\
CDFA~\cite{cdfa2024}       & ECCV 2024    & 0.953 & 0.938 & 0.881 & 0.830 & 0.954 & 0.911 \\
ProDet$^{*}$~\cite{prodet2024} & NeurIPS 2024 & 0.948 & 0.926 & 0.828 & 0.707 & 0.901 & 0.862 \\
FA$^{*}$~\cite{fa2025}     & CVPR 2025    & \textbf{0.973} & \underline{0.956} & 0.851 & \underline{0.869} & 0.960 & 0.922 \\
Effort$^{*}$~\cite{effort2025} & ICML 2025 & 0.967 & \underline{0.956} & 0.909 & 0.843 & \underline{0.965} & 0.928 \\
SAFE$^{*}$~\cite{safe2026} & AAAI 2026    & 0.946 & \underline{0.956} & \textbf{0.935} & 0.863 & \textbf{0.973} & \underline{0.935} \\
DFD-HR$^{*}$~\cite{dfdhr2026} & CVPR 2026 & 0.937 & 0.938 & 0.912 & \textbf{0.882} & 0.952 & 0.924 \\
\midrule
EASSA & This work & \underline{0.970} & \textbf{0.967} & \underline{0.922} & 0.868 & 0.958 & \textbf{0.937} \\
\bottomrule
\end{tabular}
\end{table*}

\subsection{Cross-Manipulation and Entire-Face-Synthesis Evaluation on DF40}

We further evaluate cross-forgery generalization on the FF-domain split of DF40, which spans two
regimes: face swapping and entire-face synthesis. Table~\ref{tab:df40_faceswap} reports video-level
AUC on face-swapping methods. EASSA obtains the highest average (0.965) and the best score on three of the seven methods. The remaining gap concentrates on BlendFace, where EASSA trails the strongest baseline by 0.018;
its blending pipeline departs most from the FF++ construction protocol, so we conjecture that less
of the evidence
shared by the source environments carries over.

Table~\ref{tab:df40_efs} reports the entire-face-synthesis subset, following the AUC/AP/EER format
used in prior DF40 summaries. EASSA reduces the average EER to 5.9. The advantage is most visible on the diffusion-based generators: on the hardest
DDIM subset, EASSA attains 0.922 AUC where all published baselines remain below 0.902. Fully synthesized faces share no blending pipeline with the source data, so this is where evidence
tied to the source manipulations has the least purchase; the ranking is consistent with a decision
that draws on what the training sources have in common.

\begin{table*}[!t]
\centering
\small
\setlength{\tabcolsep}{5pt}
\caption{DF40 cross-forgery evaluation on face-swapping methods. All models are trained on FF++
(c23) and tested on the FF-domain split of DF40; we present video-level AUC scores. Protocol
conventions as in Table~\ref{tab:frame_cross_dataset}.}
\label{tab:df40_faceswap}
\begin{tabular}{l|c|ccccccc|c}
\toprule
Method & Venue & UniFace & BlendFace & MobSwap & e4s & FaceDancer & FSGAN & SimSwap & Avg. \\
\midrule
IID~\cite{iid2023}        & CVPR 2023    & 0.839 & 0.789 & 0.888 & 0.766 & 0.844 & 0.927 & 0.644 & 0.814 \\
AltFreezing~\cite{altfreezing2023} & CVPR 2023 & 0.947 & \textbf{0.951} & 0.851 & 0.605 & 0.836 & 0.958 & 0.797 & 0.849 \\
LSDA~\cite{lsda2024}      & CVPR 2024    & 0.872 & 0.875 & 0.930 & 0.694 & 0.721 & 0.939 & 0.793 & 0.832 \\
CDFA~\cite{cdfa2024}      & ECCV 2024    & 0.762 & 0.756 & 0.823 & 0.631 & 0.803 & 0.942 & 0.757 & 0.782 \\
ProDet$^{*}$~\cite{prodet2024} & NeurIPS 2024 & 0.908 & 0.929 & 0.975 & 0.771 & 0.747 & 0.928 & 0.844 & 0.872 \\
Effort$^{*}$~\cite{effort2025} & ICML 2025 & \underline{0.962} & 0.873 & 0.953 & 0.983 & 0.926 & 0.957 & 0.926 & 0.940 \\
FA$^{*}$~\cite{fa2025}    & CVPR 2025    & 0.951 & 0.880 & 0.979 & 0.969 & 0.946 & 0.975 & 0.913 & 0.945 \\
StA~\cite{sta2025}        & CVPR 2025    & 0.960 & 0.906 & 0.946 & 0.980 & 0.912 & 0.964 & 0.931 & 0.943 \\
SAFE$^{*}$~\cite{safe2026}& AAAI 2026    & 0.960 & 0.919 & \textbf{0.984} & \underline{0.989} & \textbf{0.959} & \underline{0.982} & \textbf{0.949} & \underline{0.963} \\
\midrule
EASSA & This work & \textbf{0.965} & \underline{0.933} & \underline{0.982} & \textbf{0.992} & \underline{0.957} & \textbf{0.986} & \underline{0.943} & \textbf{0.965} \\
\bottomrule
\end{tabular}
\end{table*}

\begin{table*}[!t]
\centering
\footnotesize
\setlength{\tabcolsep}{2.8pt}
\caption{DF40 cross-forgery evaluation on entire-face-synthesis methods. Protocol conventions as in
Table~\ref{tab:frame_cross_dataset}. AUC and AP are higher-is-better; EER is lower-is-better and
reported in percent.}
\label{tab:df40_efs}
\begin{tabular}{l|ccc|ccc|ccc|ccc|ccc|ccc}
\toprule
\multirow{2}{*}{Method} & \multicolumn{3}{c|}{VQGAN} & \multicolumn{3}{c|}{StyleGAN2} & \multicolumn{3}{c|}{sd2.1} & \multicolumn{3}{c|}{RDDM} & \multicolumn{3}{c|}{DDIM} & \multicolumn{3}{c}{Avg.} \\
\cmidrule(lr){2-4}\cmidrule(lr){5-7}\cmidrule(lr){8-10}\cmidrule(lr){11-13}\cmidrule(lr){14-16}\cmidrule(lr){17-19}
 & AUC & AP & EER & AUC & AP & EER & AUC & AP & EER & AUC & AP & EER & AUC & AP & EER & AUC & AP & EER \\
\midrule
SPSL~\cite{spsl2021}      & 0.650 & 0.574 & 39.6 & 0.854 & 0.829 & 23.3 & 0.702 & 0.577 & 35.1 & 0.382 & 0.363 & 60.9 & 0.806 & 0.769 & 27.0 & 0.679 & 0.622 & 37.2 \\
SRM~\cite{srm2021}        & 0.672 & 0.588 & 38.5 & 0.897 & 0.821 & 17.8 & 0.878 & 0.827 & 19.5 & 0.814 & 0.746 & 25.4 & 0.814 & 0.746 & 25.3 & 0.815 & 0.746 & 25.3 \\
Recce~\cite{recce2022}    & 0.805 & 0.758 & 27.2 & 0.968 & 0.956 & 9.9 & 0.947 & 0.925 & 11.9 & 0.740 & 0.559 & 29.8 & 0.782 & 0.719 & 24.6 & 0.849 & 0.783 & 20.7 \\
UCF~\cite{ucf2023}        & 0.772 & 0.719 & 30.3 & 0.914 & 0.906 & 16.7 & 0.939 & 0.922 & 12.6 & 0.712 & 0.535 & 33.2 & 0.838 & 0.808 & 24.6 & 0.835 & 0.778 & 23.5 \\
ProDet$^{*}$~\cite{prodet2024} & 0.781 & 0.722 & 29.1 & 0.929 & 0.885 & 14.1 & 0.971 & 0.953 & 7.9 & 0.581 & 0.452 & 43.0 & 0.895 & 0.840 & 17.8 & 0.831 & 0.770 & 22.4 \\
FA$^{*}$~\cite{fa2025}    & 0.940 & 0.939 & 12.6 & \underline{0.997} & \underline{0.996} & \underline{2.1} & 0.955 & 0.947 & 11.2 & 0.903 & 0.863 & 17.0 & 0.712 & 0.681 & 34.0 & 0.901 & 0.885 & 15.4 \\
SAFE$^{*}$~\cite{safe2026}& \underline{0.998} & \underline{0.997} & \underline{1.9} & 0.995 & 0.993 & 3.0 & 0.985 & 0.980 & 5.4 & \textbf{0.979} & \textbf{0.970} & \textbf{7.1} & \underline{0.900} & \underline{0.876} & \underline{17.7} & \underline{0.971} & \underline{0.963} & 7.0 \\
DFD-HR$^{*}$~\cite{dfdhr2026} & 0.997 & 0.996 & 2.1 & \textbf{0.998} & \textbf{0.997} & \textbf{0.9} & \textbf{0.996} & \textbf{0.994} & \textbf{2.5} & 0.958 & 0.923 & \underline{9.1} & 0.899 & 0.855 & 19.2 & 0.970 & 0.953 & \underline{6.8} \\
\midrule
EASSA & \textbf{0.999} & \textbf{0.999} & \textbf{0.7} & \textbf{0.998} & \textbf{0.997} & \underline{2.1} & \underline{0.992} & \underline{0.989} & \underline{4.0} & \underline{0.978} & \underline{0.966} & \textbf{7.1} & \textbf{0.922} & \textbf{0.886} & \textbf{15.8} & \textbf{0.978} & \textbf{0.967} & \textbf{5.9} \\
\bottomrule
\end{tabular}
\end{table*}

\subsection{Robustness to Image Degradations}

\begin{figure*}[!t]
\centering
\includegraphics[width=0.98\textwidth]{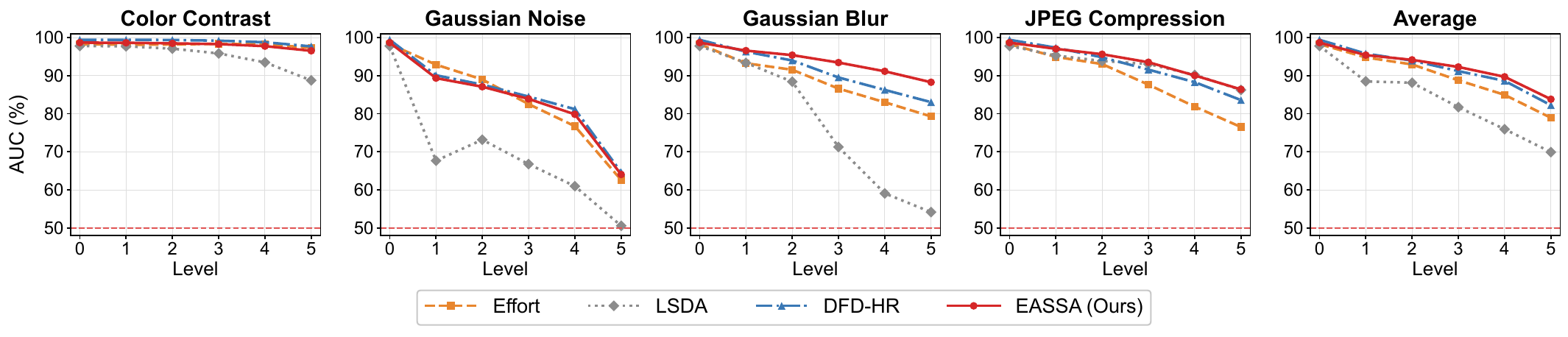}
\caption{Robustness of EASSA and three recent detectors on the FF++~\cite{faceforensics} test videos
under DeeperForensics-style~\cite{deeperforensics2020} online degradations, reported as video-level
AUC (\%). Panels report color contrast, Gaussian noise, Gaussian blur, JPEG compression, and their
equally weighted average, from severity 0 (clean) to 5.}
\label{fig:robustness}
\end{figure*}

Finally, we evaluate robustness under four image degradations---color contrast, Gaussian noise,
Gaussian blur and JPEG compression---at severity levels from 0 (clean) to 5.
Fig.~\ref{fig:robustness} reports each degradation together with their equally weighted average.
Color contrast changes little for three of the four detectors, so the average is governed by the
destructive corruptions. EASSA has the best average from
severity 2 onward, widening to 0.838
against 0.822 for the next best at severity 5. The advantage is clearest under Gaussian blur, where
EASSA keeps 0.883 video-level AUC at severity 5 against 0.830 for the next best, and it is also the
strongest under JPEG compression (0.864). Under Gaussian
noise every detector degrades sharply at the highest severity.

\subsection{Ablation Study and Analysis}

Our ablation study consists of four parts: a component ablation, different assignments of the real samples,
partitions unrelated to the forgery process, and same-rank and matched-capacity baselines.

\noindent\textbf{Component ablation.}
Table~\ref{tab:component_ablation} merges the two geometric terms into
$L_{\mathrm{geo}}=L_{\mathrm{orth}}+L_{\mathrm{align}}$. ``Env'' denotes the use of labeled
source-group partitions, which is what lets the environment-specific local projections and the
environment-wise terms act at all. Environment partitioning alone brings a modest gain (0.918 vs.
0.912): without further constraints the detector has little mechanism for exploiting the partition.
On top of it, the weak IRM term alone lifts the average to 0.934 and is strong on DFDC, whereas the
merged geometric objective alone reaches 0.939 with the largest gains on the Celeb-style targets.
The two constraints are complementary: the environment-wise signal favors transfer under heavier
distribution shift, the subspace geometry drives Celeb-style transfer, and their combination gives
the most balanced result (0.941).

\begin{table}[!t]
\centering
\small
\setlength{\tabcolsep}{3pt}
\caption{Component ablation of EASSA. All variants are trained on FF++ (c23) with the backbone, the
schedule and the hyperparameters of the final configuration, with the two geometric terms merged
into $L_{\mathrm{geo}}=L_{\mathrm{orth}}+L_{\mathrm{align}}$. A tick marks an enabled component, and
``Env'' denotes the use of labeled source-group partitions. Results are video-level AUC on four
unseen targets; bold marks the best value.}
\label{tab:component_ablation}
\begin{tabular}{ccc|cccc|c}
\toprule
\multicolumn{3}{c|}{Component} & \multicolumn{4}{c|}{Video-level AUC} & \multirow{2}{*}{Avg.} \\
\cmidrule(lr){1-3}\cmidrule(lr){4-7}
Env & $L_{\mathrm{geo}}$ & $L_{\mathrm{IRM}}$ & CDF-v1 & CDF-v2 & DFDC & DFD & \\
\midrule
$\times$ & $\times$ & $\times$ & 0.947 & 0.927 & 0.838 & 0.934 & 0.912 \\
$\checkmark$ & $\times$ & $\times$ & 0.955 & 0.937 & 0.840 & 0.940 & 0.918 \\
$\checkmark$ & $\times$ & $\checkmark$ & 0.957 & 0.952 & \textbf{0.884} & 0.943 & 0.934 \\
$\checkmark$ & $\checkmark$ & $\times$ & 0.968 & 0.966 & 0.867 & 0.957 & 0.939 \\
\midrule
$\checkmark$ & $\checkmark$ & $\checkmark$ & \textbf{0.970} & \textbf{0.967} & 0.868 & \textbf{0.958} & \textbf{0.941} \\
\bottomrule
\end{tabular}
\end{table}

\noindent\textbf{Different assignments of the real samples.}
Real samples belong to no manipulation method and have to be placed somewhere, so the result could
depend on where they land. Table~\ref{tab:controlled} adds two rows, \emph{real assign. A} and
\emph{real assign. B}, that retrain EASSA with a different deterministic assignment of the real
samples; the two differ by only 0.1 points and both stay within 0.2 points of the main configuration.
The gain is therefore insensitive to where they are placed.

\noindent\textbf{Partitions unrelated to the forgery process.}
\emph{Random groups} keeps the full architecture but assigns groups at random; \emph{identity
groups} keeps it as well but partitions the samples by source-video identity. Neither partition
carries information about how a forgery was produced. As shown in Table~\ref{tab:controlled}, random
groups lose 0.8--1.1 and identity groups 1.7--1.9 points relative to the runs that use manipulation
labels, roughly half to all of the 1.6--1.8-point gain over the shared-only baseline. The
routing therefore draws on a partition aligned with the forgery-generation process, not on the
presence of a partition.

\noindent\textbf{Same-rank and matched-capacity baselines.}
\emph{Shared-only} removes the local subspaces and keeps the shared projection at the same rank,
still under $L_{\mathrm{orth}}$, with $L_{\mathrm{align}}$ inactive for lack of local bases, so it is
the model a practitioner would obtain without source labels.
\emph{Shared-only + MLP} adds a residual MLP sized to match the parameter count of the local
subspaces. The last two rows of
Table~\ref{tab:controlled} give routing a gain of 1.6--1.8 points of average video AUC over the
former and 1.4--1.6 over the latter, with the difference concentrated on CDF-v2 (2.4 points) and
DFDC (2.1) and only 0.4 on DFD, where the parameter-matched variant already reaches 0.954. The gain
is therefore attributable to the routing itself rather than to the dimensionality of the projection
or to the parameter budget.

\begin{table}[!t]
\centering
\small
\setlength{\tabcolsep}{3.8pt}
\caption{Controlled evaluation of how the source structure is used. All rows are trained on FF++
(c23) and share the encoder, the schedule and the hyperparameters; only the use of source structure
changes. Results are video-level AUC on four unseen targets. Bold and underline mark the best and
second-best values.}
\label{tab:controlled}
\begin{tabular}{l|cccc|c}
\toprule
Configuration & CDF-v1 & CDF-v2 & DFDC & DFD & Avg. \\
\midrule
EASSA           & \textbf{0.970} & 0.967 & \underline{0.868} & \textbf{0.958} & \textbf{0.941} \\
real assign.\ A & \underline{0.968} & \textbf{0.969} & \textbf{0.871} & 0.952 & \underline{0.940} \\
real assign.\ B & 0.967 & \underline{0.968} & 0.863 & \underline{0.956} & 0.939 \\
\midrule
random groups   & 0.967 & 0.937 & 0.864 & 0.953 & 0.930 \\
identity groups & 0.956 & 0.935 & 0.857 & 0.941 & 0.922 \\
\midrule
shared-only     & 0.965 & 0.933 & 0.855 & 0.938 & 0.923 \\
shared-only+MLP & 0.956 & 0.943 & 0.847 & 0.954 & 0.925 \\
\bottomrule
\end{tabular}
\end{table}

\subsection{Decision-Level Analysis}

Although the ablation results demonstrate the effectiveness of environment routing, they do not
reveal whether the detector relies on source-specific features. We therefore discuss how much of the
decision is carried by the directions along which the source groups differ. From the fake training
samples we compute one mean feature per source group; centring these means leaves a set that spans at
most $N-1$ directions, and we keep its leading $k\leq3$ directions as the reference subspace, which
already spans everything the four centred means can express. For a linear classifier we then compute,
in the $r$-dimensional shared coordinate, two quantities: the fraction of its decision-weight energy
that falls inside the reference subspace, and the fraction that a random subspace of the same
dimension captures. Their ratio
is the reliance $\rho$, so that $\rho=1$ is the random level. The $p$ value is a Monte Carlo
test~\cite{hope1968}: it repeats this comparison with $5\,000$ random subspaces of the same
dimension and is the fraction of them whose reliance is at least as large as the observed $\rho$.

\begin{figure}[!t]
\centering
\includegraphics[width=\columnwidth]{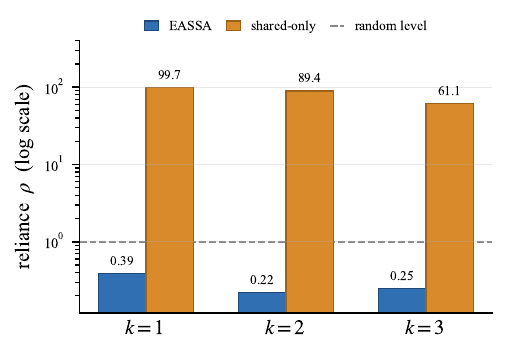}
\caption{Reliance of the decision on the source-discriminative directions at $k=1,2,3$; bars are
log-scaled. Values near the random-subspace level of one indicate no preferential use. EASSA places
little weight on these directions, whereas the shared-only model concentrates two orders of
magnitude more weight on them.}
\label{fig:reliance}
\end{figure}

The results in Fig.~\ref{fig:reliance} show that EASSA exhibits substantially lower reliance on source-discriminative directions, with scores ranging from 0.22 to 0.39 and no significant excess over the random-subspace level ($p\geq0.53$). In contrast, the shared-only baseline shows significantly higher reliance (61--100, $p<0.001$). The
key distinction is that EASSA reduces the classifier's dependence on these directions rather than
eliminating them from the feature space, so its decision relies less on the directions that separate
source groups.

\section{Conclusion}

This paper proposed Environment-Adaptive Shared Subspace Alignment (EASSA) to improve deepfake detection generalization by explicitly modeling environment-specific forgery characteristics. EASSA jointly learns environment-specific local subspaces and a shared subspace, enabling transferable forgery representation learning while requiring only the shared projection during inference. Extensive experiments demonstrate superior generalization, achieving an average video-level AUC of 0.937 across five unseen datasets, an average EER of 5.9\% on DF40 entire-face synthesis, and strong robustness under increasing degradation severity. Ablation studies validate the effectiveness of the three components, and a decision-level analysis shows that the trained detector relies less on the directions that separate source groups than pooled training does. Nevertheless, EASSA requires predefined environment labels. Future work will explore automatic environment discovery and more flexible environment partitioning strategies.
\section*{LLM Usage Statement}

A large language model assistant (ChatGPT) was used during this work. Its use was confined to four
activities: polishing the grammar and wording of the manuscript; reviewing the code for errors;
diagnosing the causes of code failures; and reviewing drafts of this paper, where it suggested
improvements to the argument, the structure and the presentation. The model did not generate
experimental data and did not select or interpret results independently. Every number reported here
comes from the authors' own runs and was checked against the raw logs, and all scientific claims,
the experimental design and the final text remain the responsibility of the authors.

{
  \small
  \bibliographystyle{ieeenat_fullname}
  \bibliography{eassa,new_refs}
}

\end{document}